\documentclass[letterpaper,10pt,conference]{ieeeconf}

\IEEEoverridecommandlockouts
\usepackage{amsmath}
\usepackage{amssymb}
\usepackage{booktabs}
\usepackage{etoolbox}
\makeatletter
\patchcmd{\@makecaption}
  {\footnotesize\scshape #2}
  {\footnotesize\normalfont\MakeUppercase{#2}}
  {}{\PackageError{draftpilot}{Cannot apply table caption style}{Check the ieeeconf caption definition.}}
\makeatother
\usepackage{graphicx}
\usepackage{tikz}
\usetikzlibrary{arrows.meta,positioning}
\definecolor{cObs}{HTML}{E7F0FA}
\definecolor{cFrz}{HTML}{E6E6F0}
\definecolor{cFrzE}{HTML}{6F6F8C}
\definecolor{cTrn}{HTML}{FBE4C4}
\definecolor{cTrnE}{HTML}{C07E20}
\definecolor{cCrt}{HTML}{DEEFE2}
\definecolor{cCrtE}{HTML}{3F8A52}
\definecolor{cHum}{HTML}{F8DAE5}
\definecolor{cHumE}{HTML}{AE4B75}
\definecolor{cBuf}{HTML}{FFF4D8}
\definecolor{cAra}{HTML}{E9DEF4}
\definecolor{cAraE}{HTML}{6B489A}
\definecolor{cRob}{HTML}{DCEEF7}
\definecolor{cVla}{HTML}{3068B5}
\definecolor{cHil}{HTML}{C8322B}

\usepackage{url}
\usepackage{comment}
\usepackage[ruled,vlined]{algorithm2e}
\SetAlCapSkip{4pt}
\SetAlCapFnt{\normalfont\bfseries\small}
\SetAlCapNameFnt{\normalfont\small}
\SetInd{0.5em}{0.5em}

\DeclareMathSizes{7.5}{7.5}{6}{5}

\usepackage{iftex}
\ifXeTeX
  \usepackage{newtxtext,newtxmath}
\fi

\newcommand{\basepolicy}{\ensuremath{\pi_{0.5}}}
\newcommand{\editScale}{\ensuremath{\beta}}
\newcommand{\hilConfidence}{\ensuremath{\rho}}

\title{\LARGE \bf
Dual-Channel Human Intervention Learning and Variable Residual Authority for Frozen-VLA Residual RL
}

\author{Shohei Kamiguchi$^{1*\dagger}$, Fabio Cuccaro$^{1*\dagger}$,
Cristian C. Beltran Hernandez$^{1}$, and Masashi Hamaya$^{1}$%
\thanks{$^{1}$OMRON SINIC X Corporation, Tokyo, Japan.}%
\thanks{$^{*}$Work done during internships at OMRON SINIC X.}%
\thanks{$^{\dagger}$Equal contribution.}%
}

\begin{document}

\maketitle
\bstctlcite{BSTcontrol}
\thispagestyle{empty}
\suppressfloats[t]
\pagestyle{empty}

\begin{abstract}
Pretrained vision-language-action (VLA) models can be adapted to a target environment with online reinforcement learning, but updating the large model during training is costly. Where inference and learning share a single GPU, a practical alternative is to finetune the VLA once, freeze it, and leave the remaining adaptation to two small learned components: a residual policy that proposes bounded edits to the frozen model's actions, and a critic that ranks the resulting candidates. Human interventions collected during that adaptation can enter the update at three structurally different places: the residual actor that proposes corrections, the critic that ranks them, and the bound on how far a correction may depart from the proposal it edits. This paper presents a framework that uses interventions at all three. Dual-Channel Human Intervention Learning (DC-HIL) supervises the residual with the operator's correction, expressed relative to the base proposal it replaced and projected into the currently admissible range, and separately lowers the value of the autonomous actions that preceded a takeover. Variable Residual Authority (VRA) learns the bound itself from how often the operator's corrections exceed it, with the entropy target adjusted so that the temperature does not chase the bound as it moves. On three real manipulation tasks DC-HIL + VRA outperforms an otherwise identical baseline that also collects human interventions but replays them as ordinary training data. The advantage persists when that baseline is run at the same, larger correction bound the learned authority reaches, indicating that the gain comes from how the interventions are used rather than from a wider bound alone.

\end{abstract}

\section{Introduction}
\label{sec:introduction}

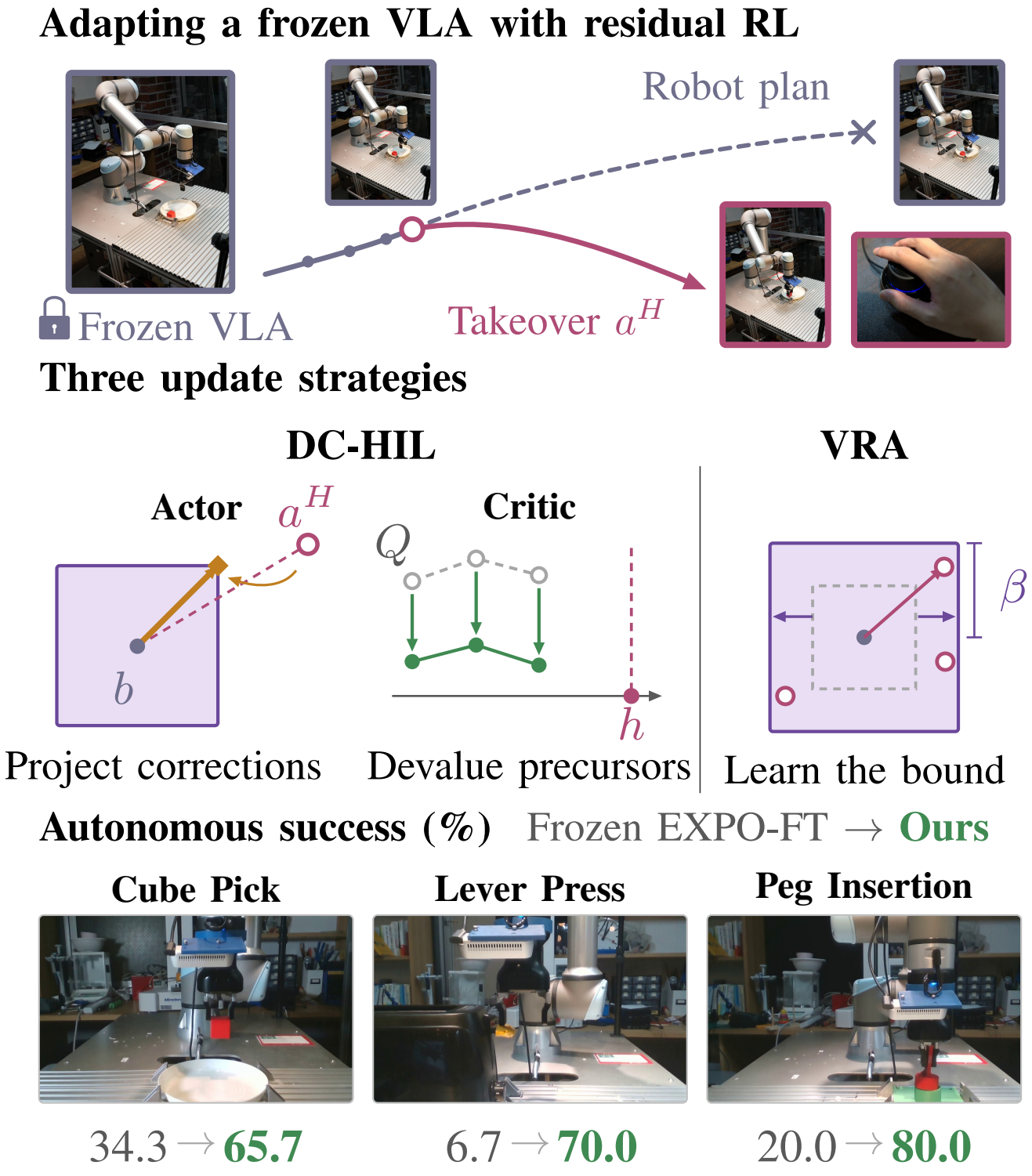
\begin{figure}[t]
\centering
\begin{tikzpicture}[
  x=1mm, y=-1mm,
  every node/.style={inner sep=0pt, outer sep=0pt},
  heading/.style={font=\bfseries\fontsize{10}{11}\selectfont},
  subheading/.style={font=\bfseries\fontsize{9}{10}\selectfont},
  lab/.style={font=\fontsize{10}{11.25}\selectfont},
  mathlab/.style={font=\fontsize{9}{10}\selectfont, scale=1.25},
  arrow/.style={-{Triangle[length=3.2pt,width=2.5pt]}, line width=0.65pt},
  bound/.style={draw=cAraE, fill=cAra, line width=0.8pt, rounded corners=0.7pt},
  human/.style={draw=cHumE, fill=white, line width=0.9pt},
  photo/.style={rounded corners=0.8pt}
]
\path[use as bounding box] (0,0) rectangle (86,98.3);

\node[heading, anchor=north west] at (1.7,0)
  {Adapting a frozen VLA with residual RL};

\begin{scope}
  \clip[photo] (4.2,5.5) rectangle (18.0,23.89);
  \pgfmathsetlengthmacro{\sourcewidth}{4240/1800*13.8*1mm}
  \node[anchor=north west] at ({4.2-13.8*650/1800},{5.5-13.8*300/1800})
    {\includegraphics[width=\sourcewidth]{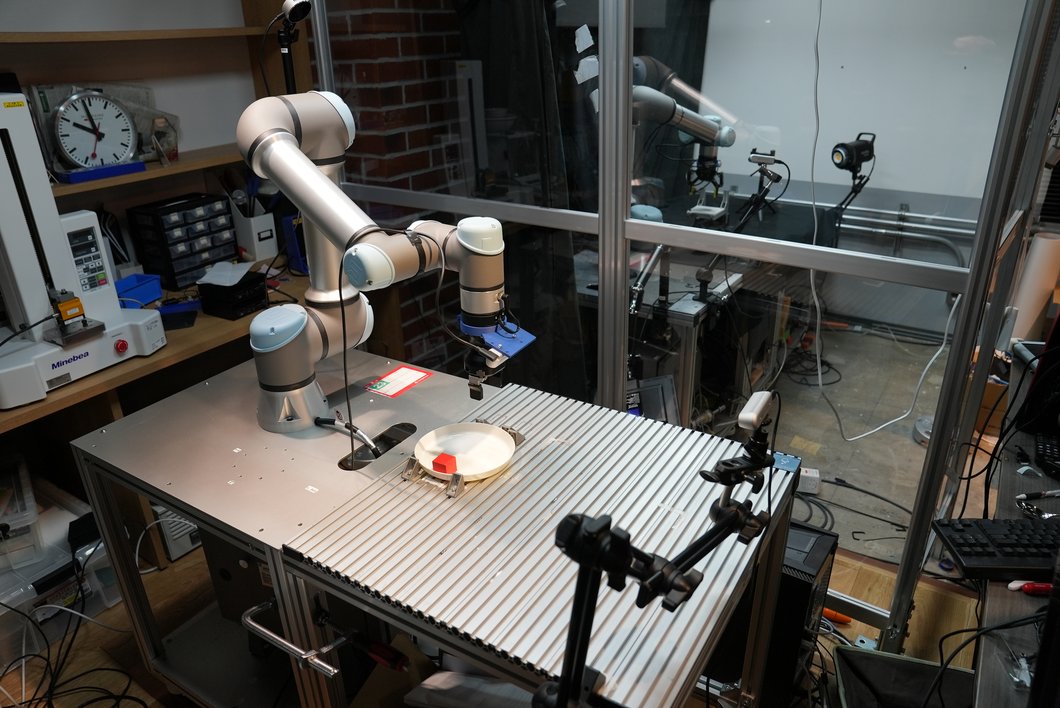}};
\end{scope}
\draw[photo, cFrzE, line width=1.5pt] (4.2,5.5) rectangle (18.0,23.89);
\begin{scope}
  \clip[photo] (26.1,4.6) rectangle (35.0,16.46);
  \pgfmathsetlengthmacro{\sourcewidth}{4240/1800*8.9*1mm}
  \node[anchor=north west] at ({26.1-8.9*650/1800},{4.6-8.9*300/1800})
    {\includegraphics[width=\sourcewidth]{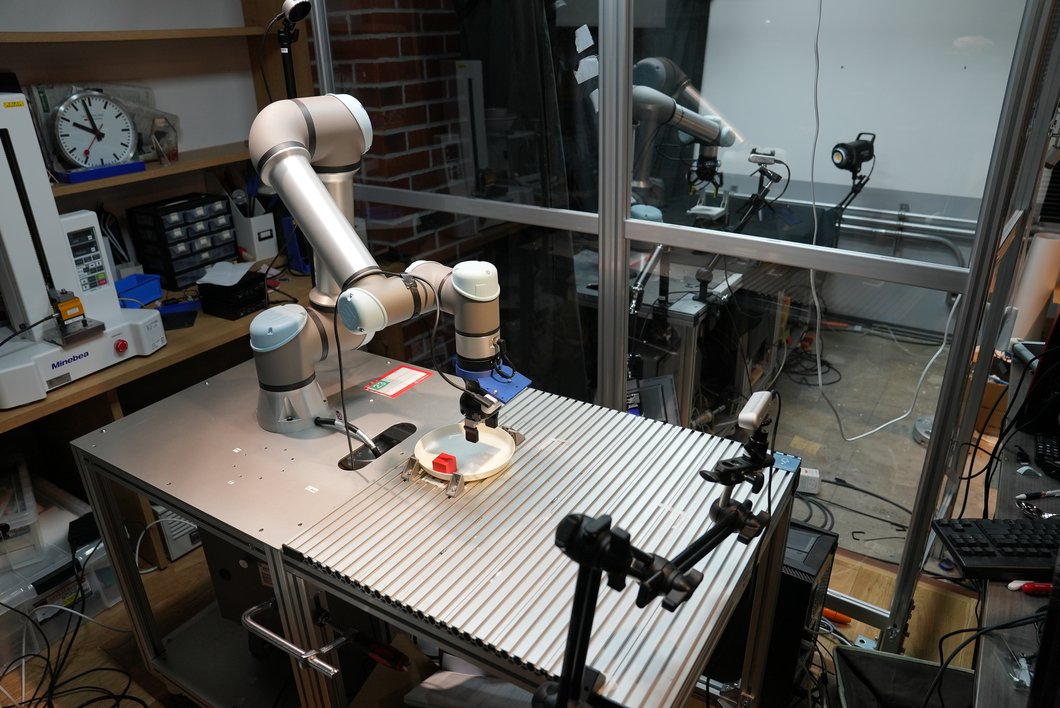}};
\end{scope}
\draw[photo, cFrzE, line width=1.5pt] (26.1,4.6) rectangle (35.0,16.46);
\begin{scope}
  \clip[photo] (74.1,4.6) rectangle (83.0,16.46);
  \pgfmathsetlengthmacro{\sourcewidth}{4240/1800*8.9*1mm}
  \node[anchor=north west] at ({74.1-8.9*650/1800},{4.6-8.9*300/1800})
    {\includegraphics[width=\sourcewidth]{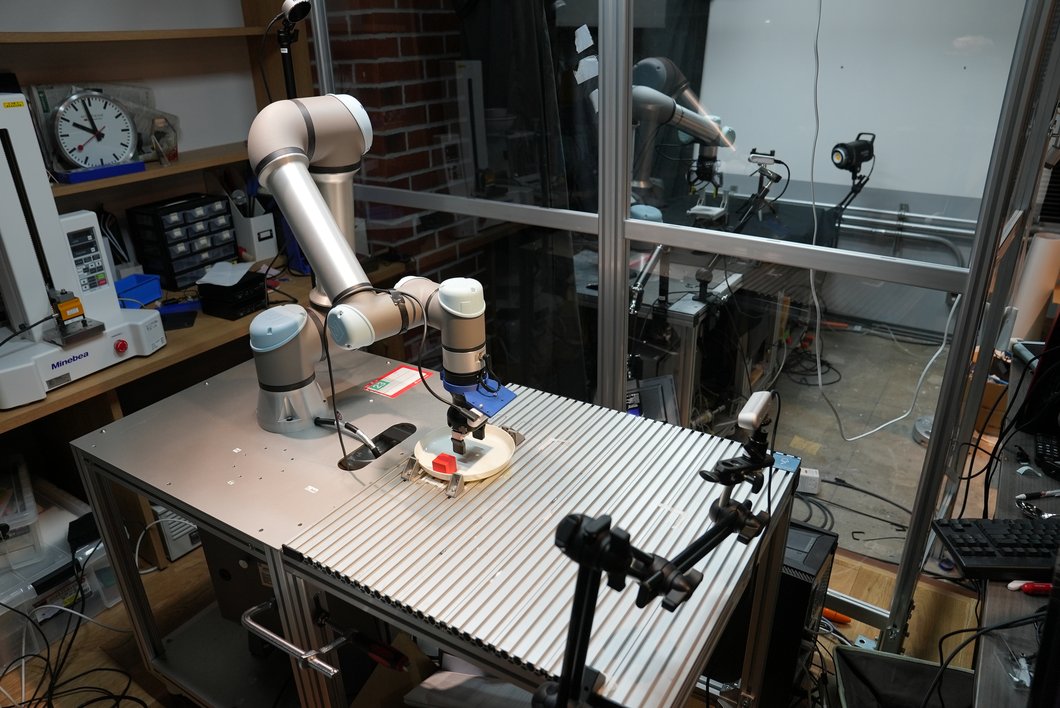}};
\end{scope}
\draw[photo, cFrzE, line width=1.5pt] (74.1,4.6) rectangle (83.0,16.46);
\begin{scope}
  \clip[photo] (59.4,16.6) rectangle (68.3,28.46);
  \pgfmathsetlengthmacro{\sourcewidth}{4240/1800*8.9*1mm}
  \node[anchor=north west] at ({59.4-8.9*650/1800},{16.6-8.9*300/1800})
    {\includegraphics[width=\sourcewidth]{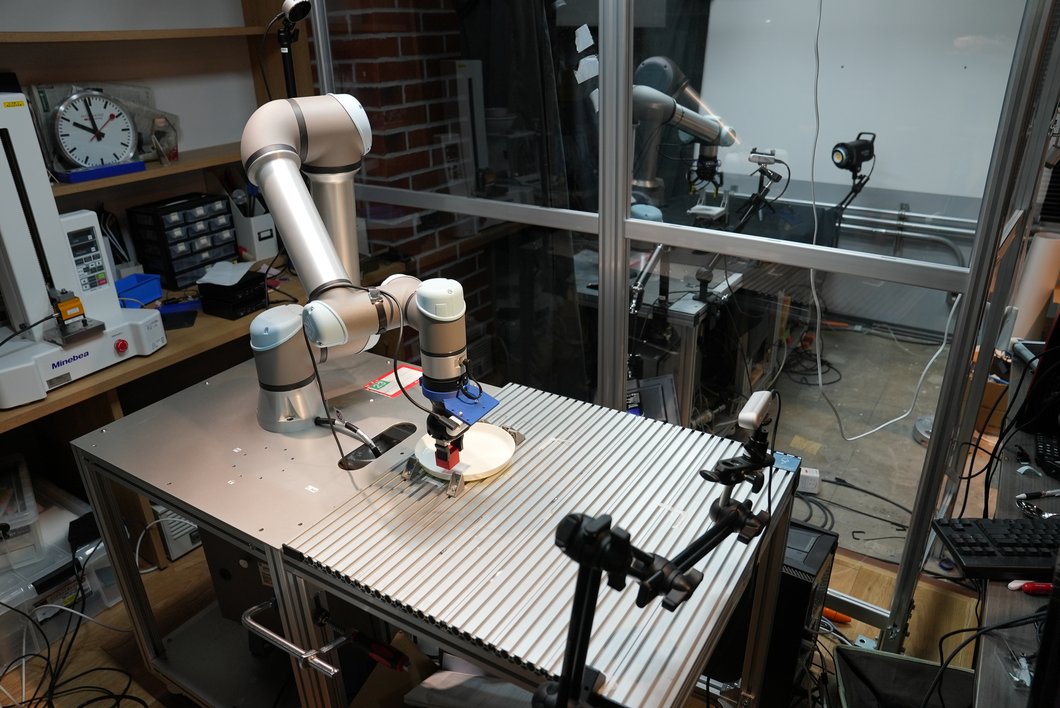}};
\end{scope}
\draw[photo, cHumE, line width=1.5pt] (59.4,16.6) rectangle (68.3,28.46);
\begin{scope}
  \clip[photo] (70.5,19.16) rectangle (83.5,28.46);
  \node[anchor=north west] at (70.5,18.96)
    {\includegraphics[width=13mm]{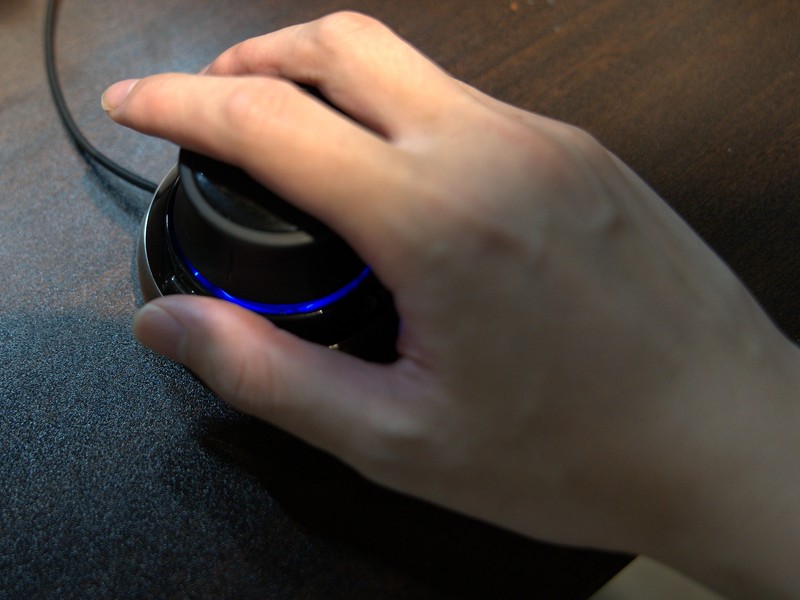}};
\end{scope}
\draw[photo, cHumE, line width=1.5pt] (70.5,19.16) rectangle (83.5,28.46);

\draw[cFrzE, line width=1.25pt, line cap=round]
  (20.8,22.5) .. controls (25.5,21.2) and (29.8,20.1) .. (33.2,18.7);
\foreach \x/\y in {24.4/21.43,27.9/20.55,31.0/19.52}
  \fill[cFrzE] (\x,\y) circle[radius=0.5mm];
\draw[cFrzE, line width=1.05pt, line cap=round,
      dash pattern=on 2.5pt off 2pt]
  (33.2,18.7) .. controls (41.9,15.0) and (58.0,11.5) .. (71.3,10.5);
\draw[cFrzE, line width=1.15pt, line cap=round]
  (70.45,9.65) -- (72.15,11.35) (70.45,11.35) -- (72.15,9.65);
\node[lab, text=cFrzE, anchor=south east] at (68.5,8.5) {Robot plan};
\draw[-{Triangle[length=5.6pt,width=4pt]}, cHumE,
      line width=1.25pt, line cap=round]
  (33.2,18.7) .. controls (41.0,17.2) and (48.9,20.0) .. (58.1,23.8);
\draw[human, line width=1.15pt] (33.2,18.7) circle[radius=0.9mm];
\node[lab, text=cHumE, anchor=north] at (45.5,24.6) {Takeover $a^H$};

\draw[cFrzE, line width=0.7pt, rounded corners=1.7pt]
  (2.2,26.5) -- (2.2,25.65) .. controls (2.2,24.25) and (3.8,24.25) .. (3.8,25.65)
  -- (3.8,26.5);
\fill[cFrzE, rounded corners=0.6pt] (1.7,26.0) rectangle (4.3,28.0);
\fill[white] (3.0,26.9) circle[radius=0.19mm];
\draw[white, line width=0.45pt] (3.0,26.9) -- (3.0,27.5);
\node[lab, text=cFrzE, anchor=west] at (5.0,26.9) {Frozen VLA};

\node[heading, anchor=west] at (1.7,31.5) {Three update strategies};
\begin{scope}[yshift=-3.8mm]
\node[heading] at (28.9,33.1) {DC-HIL};
\node[heading] at (71.4,33.1) {VRA};
\node[subheading] at (15.0,38.3) {Actor};
\node[subheading] at (43.1,38.3) {Critic};
\draw[black!80, line width=0.3pt] (57.5,34.9) -- (57.5,62.5);

\draw[bound] (3.2,43.3) rectangle (16.8,56.8);
\draw[cHumE, line width=0.65pt, dash pattern=on 2pt off 1.6pt]
  (10.0,50.1) -- (24.4,41.5);
\draw[arrow, cTrnE, line width=1.4pt]
  (10.0,50.1) -- (16.8,43.3);
\fill[cTrnE] (16.8,42.4) -- (17.7,43.3) -- (16.8,44.2)
  -- (15.9,43.3) -- cycle;
\draw[arrow, cTrnE, line width=0.6pt]
  (23.4,43.7) .. controls (22.3,45.2) and (20.0,45.1) .. (17.6,44.3);
\fill[cFrzE] (10.0,50.1) circle[radius=0.65mm];
\draw[human, line width=1.05pt] (24.4,41.5) circle[radius=0.8mm];
\node[mathlab, text=cFrzE] at (8.8,53.6) {$b$};
\node[mathlab, text=cHumE, anchor=south] at (24.4,40.0) {$a^H$};
\node[lab] at (12.2,60.5) {Project corrections};

\node[mathlab, text=black!65] at (31.6,41.6) {$Q$};
\draw[black!35, line width=0.75pt, dash pattern=on 2pt off 1.5pt]
  (33.2,44.6) -- (38.6,42.7) -- (43.9,44.1);
\draw[cCrtE, line width=0.8pt]
  (33.2,51.4) -- (38.6,50.0) -- (43.9,51.7);
\foreach \x/\before/\after in {33.2/44.6/51.4,38.6/42.7/50.0,43.9/44.1/51.7} {
  \draw[arrow, cCrtE, line width=0.8pt]
    (\x,{\before+1.1}) -- (\x,{\after-0.8});
  \draw[black!35, fill=white, line width=0.8pt]
    (\x,\before) circle[radius=0.62mm];
  \fill[cCrtE] (\x,\after) circle[radius=0.64mm];
}
\draw[arrow, black!65, line width=0.5pt] (31.5,54.3) -- (54.3,54.3);
\draw[cHumE, line width=0.7pt, dash pattern=on 2pt off 1.6pt]
  (51.7,41.8) -- (51.7,54.3);
\fill[cHumE] (51.7,54.3) circle[radius=0.67mm];
\node[mathlab, text=cHumE] at (51.7,56.6) {$h$};
\node[lab] at (43.1,60.5) {Devalue precursors};

\draw[bound] (63.4,41.4) rectangle (79.3,57.3);
\draw[black!35, line width=0.7pt, dash pattern=on 1.8pt off 1.5pt]
  (67.0,45.0) rectangle (75.7,53.7);
\draw[arrow, cAraE] (67.0,47.6) -- (63.6,47.6);
\draw[arrow, cAraE] (75.9,47.6) -- (79.1,47.6);
\fill[cFrzE] (71.35,49.35) circle[radius=0.65mm];
\draw[arrow, cHumE, line width=0.8pt] (71.35,49.35) -- (78.1,43.4);
\foreach \x/\y in {78.1/43.4,78.2/51.4,64.7/54.3}
  \draw[human] (\x,\y) circle[radius=0.7mm];
\draw[cAraE, line width=0.5pt]
  (80.0,41.4) -- (81.3,41.4)
  (80.65,41.4) -- (80.65,49.35)
  (80.0,49.35) -- (81.3,49.35);
\node[mathlab, text=cAraE] at (84.0,45.4) {$\beta$};
\node[lab] at (71.4,60.5) {Learn the bound};

\node[heading, anchor=base west] (success-heading) at (1.7,66.5)
  {Autonomous success (\%)};
\node[lab, font=\fontsize{10}{11}\selectfont, text=black!65, anchor=base west]
  at ([xshift=3mm]success-heading.base east)
  {Frozen EXPO-FT $\rightarrow$ \textcolor{cCrtE}{\textbf{Ours}}};

\def\x{1.7}
  \node[subheading] at ({\x+13.25},70.6) {Cube Pick};
  \begin{scope}
    \clip[rounded corners=1.1pt] (\x,72.8) rectangle ({\x+26.5},88.65);
    \node[anchor=center] at ({\x+13.25},80.725)
      {\includegraphics[width=26.5mm]{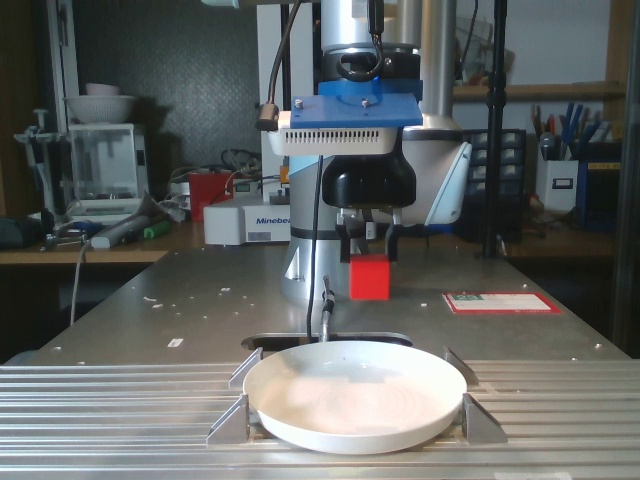}};
  \end{scope}
  \draw[black!25, line width=0.4pt, rounded corners=1.1pt]
    (\x,72.8) rectangle ({\x+26.5},88.65);
\def\x{29.9}
  \node[subheading] at ({\x+13.25},70.6) {Lever Press};
  \begin{scope}
    \clip[rounded corners=1.1pt] (\x,72.8) rectangle ({\x+26.5},88.65);
    \node[anchor=center] at ({\x+13.25},80.725)
      {\includegraphics[width=26.5mm]{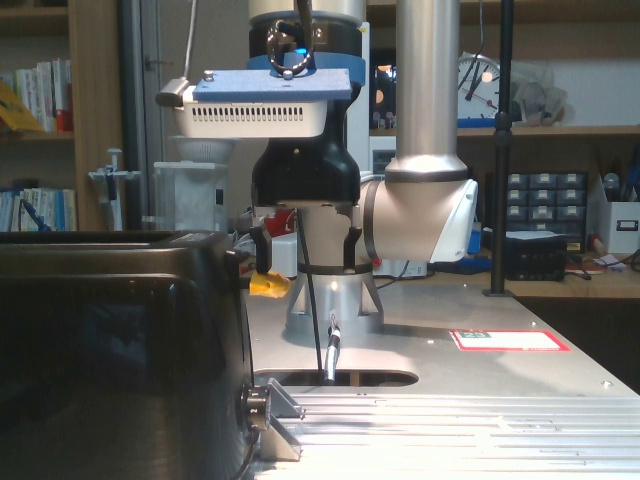}};
  \end{scope}
  \draw[black!25, line width=0.4pt, rounded corners=1.1pt]
    (\x,72.8) rectangle ({\x+26.5},88.65);
\def\x{58.1}
  \node[subheading] at ({\x+13.25},70.6) {Peg Insertion};
  \begin{scope}
    \clip[rounded corners=1.1pt] (\x,72.8) rectangle ({\x+26.5},88.65);
    \node[anchor=center] at ({\x+13.25},80.725)
      {\includegraphics[width=26.5mm]{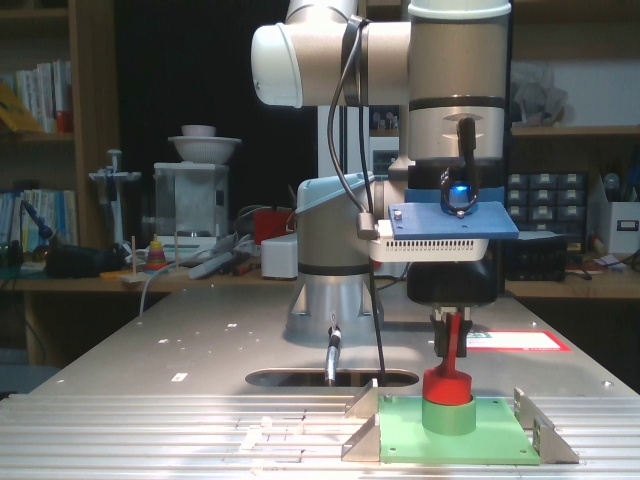}};
  \end{scope}
  \draw[black!25, line width=0.4pt, rounded corners=1.1pt]
    (\x,72.8) rectangle ({\x+26.5},88.65);

\foreach \x/\baseline/\ours in {14.95/34.3/65.7,43.15/6.7/70.0,71.35/20.0/80.0} {
  \node[font=\fontsize{11}{12}\selectfont, text=black!65, anchor=east]
    at ({\x-2.3},92.3) {\baseline};
  \node[font=\fontsize{10}{11}\selectfont, text=black!35]
    at (\x,92.3) {$\rightarrow$};
  \node[font=\bfseries\fontsize{11}{12}\selectfont, text=cCrtE, anchor=west]
    at ({\x+2.3},92.3) {\ours};
}
\end{scope}
\end{tikzpicture}
\caption{Human action $a^H$ drives three updates: DC-HIL projects the correction
$a^H-b$ from base proposal $b$ for actor supervision and lowers inconsistent
critic targets before takeover onset $h$; VRA learns the correction bound
$\beta$. The bottom compares autonomous success of
frozen-VLA EXPO-FT and DC-HIL + VRA.}
\label{fig:teaser}
\vspace{-2mm}
\end{figure}

\begin{figure*}[t]
\centering
\resizebox{\textwidth}{!}{%
\begin{tikzpicture}[
  x=1mm, y=1mm,
  panel/.style={rounded corners=2.5pt, draw=black!22, line width=0.4pt},
  ptitle/.style={font=\bfseries\footnotesize, align=center},
  box/.style={draw, rounded corners=1.6pt, align=center, inner sep=3pt,
              font=\footnotesize, minimum height=9mm, line width=0.5pt},
  chip/.style={draw, rounded corners=1pt, minimum width=4.2mm,
               minimum height=3mm, inner sep=0pt, line width=0.35pt},
  flow/.style={-{Triangle[length=4pt,width=3.2pt]}, line width=0.7pt, black!60},
  chan/.style={-{Triangle[length=4pt,width=3.4pt]}, line width=1pt},
  tag/.style={font=\footnotesize, inner sep=1.2pt, text=black!80, align=center}
]

\fill[cObs!60, panel] (0,23.5)     rectangle (32,66);
\fill[black!3,  panel] (35,23.5)   rectangle (87,66);
\fill[cCrt!50,  panel] (90.5,23.5) rectangle (128.5,66);
\fill[cHum!45,  panel] (131,23.5)  rectangle (172,66);
\fill[cBuf!65,  panel] (0,5.5)     rectangle (149,22);
\fill[cRob!75,  panel] (152,5.5)   rectangle (172,22);

\node[ptitle] at (16,63)    {Observation $s_t$};
\node[ptitle] at (55,63)    {Candidate generation};
\node[ptitle] at (109.5,63) {Selection};
\node[ptitle] at (151.5,63) {Execution};
\node[ptitle, anchor=west] at (3,20.2) {Replay buffer};

\node[box, fill=white, minimum width=27mm] at (16,54) {one external camera\\[-1pt] $+$ wrist camera};
\node[box, fill=white, minimum width=27mm] at (16,43) {end-effector pose\\[-1pt] $+$ gripper};
\node[box, fill=white, minimum width=27mm] at (16,32) {language instruction};

\node[box, fill=cFrz, draw=cFrzE, minimum width=33mm] (vla) at (58,54)
  {\textbf{frozen} $\basepolicy$ VLA\\[-1pt] $N$ base chunks};
\node[box, fill=cTrn, draw=cTrnE, minimum width=33mm] (res) at (58,38)
  {\textbf{trained} residual $\pi_\theta$\\[-1pt] $n_e$ edits on a base chunk\\[-1pt]
   $|\delta_c|\!\le\!\editScale$};
\node[box, fill=cAra, draw=cAraE, minimum width=16mm, minimum height=5mm,
      font=\footnotesize] (beta) at (58,27) {authority $\editScale$};

\foreach \i in {0,...,3} {\node[chip, fill=cFrz, draw=cFrzE] at (80.5,{57.4-\i*3.4}) {};}
\foreach \i in {0,...,3} {\node[chip, fill=cTrn, draw=cTrnE] at (80.5,{41.4-\i*3.4}) {};}
\node[tag, text=black] at (80.5,62.3) {$\mathcal{A}_t$};

\node[box, fill=white, draw=cCrtE, minimum width=32mm] (crit) at (109.5,52.75)
  {\textbf{trained} critic, $K$ heads\\[-1pt] score $=\min$ of $2$};
\node[box, fill=cCrt, draw=cCrtE, minimum width=32mm] (amax) at (109.5,36.75)
  {$\arg\max_{a\in\mathcal{A}_t} Q(s_t,a)$};

\node[box, fill=white, minimum width=33.5mm] (act) at (151.5,54) {selected chunk $a_t$};
\draw[black!70, line width=0.9pt] (158.6,38) -- (152.2,40.5);
\fill[black!70] (151.5,40.9) circle[radius=0.5mm];
\fill[cHumE]    (151.5,35.1) circle[radius=0.5mm];
\fill[black!70] (158.6,38)   circle[radius=0.5mm];
\node[box, fill=cHum, draw=cHumE, minimum width=33.5mm, minimum height=5mm,
      font=\footnotesize] (op) at (151.5,27) {human takeover $a_t$};

\draw[line width=0.7pt, black!60] (32,43) -- (37,43) -- (37,54);
\draw[line width=0.7pt, black!60] (37,43) -- (37,38);
\draw[flow] (37,54) -- (vla.west);
\draw[flow] (37,38) -- (res.west);
\draw[flow] (vla.east) -- (77.9,54);
\draw[flow] (res.east) -- (77.9,38);
\draw[line width=0.6pt, black!55] (85,29.2) -- (85,59.4);
\draw[flow] (85,46) -- (87.3,46) -- (87.3,55.25) -- (crit.west |- 0,55.25);
\draw[flow] (crit) -- (amax);
\draw[flow] (amax.east) -- (129.75,36.75) -- (129.75,54) -- (act.west);
\draw[flow] (act.south) -- (151.5,40.9);
\draw[flow, cHumE] (op.north) -- (151.5,34.6);
\draw[flow] (158.6,38) -- (170.3,38) -- (170.3,22.6);
\draw[flow] (152,16) -- (148.9,16);

\node[box, fill=white, draw=cTrnE, minimum width=46mm, minimum height=11mm] (frs) at (25,12.6)
  {\textbf{Actor}\\[-1pt]
   regresses the edit onto the\\[-1pt] correction in the frame it replaced};
\node[box, fill=white, draw=cAraE, minimum width=46mm, minimum height=11mm] (ara) at (74.5,12.6)
  {\textbf{Authority}\\[-1pt]
   moves $\editScale$ until the demanded\\[-1pt] corrections stay expressible};
\node[box, fill=white, draw=cCrtE, minimum width=46mm, minimum height=11mm] (pact) at (124,12.6)
  {\textbf{Critic}\\[-1pt]
   lowers the value of the chunks\\[-1pt] that preceded the takeover};
\node at (162,13.5) {\includegraphics[height=14mm]{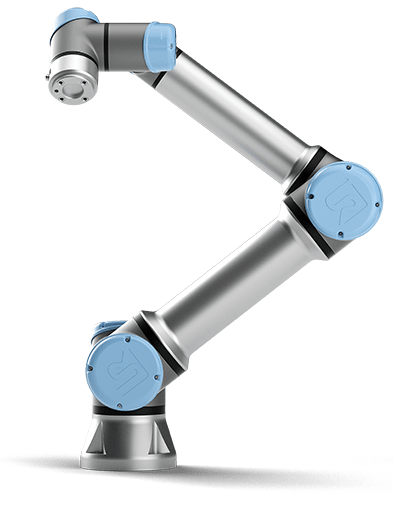}};

\draw[chan, cTrnE] (33.5,0 |- frs.north) -- (33.5,35.5) -- (res.west |- 0,35.5);
\draw[chan, cAraE] (72,0 |- ara.north) -- (72,27) -- (beta.east);
\draw[chan, cCrtE] (115,0 |- pact.north) -- (115,22.75) -- (89.5,22.75) -- (89.5,49.75) -- (crit.west |- 0,49.75);
\draw[flow] (beta.north) -- (res.south);
\end{tikzpicture}}
\caption{The system, and where a human correction re-enters it. A frozen
vision--language--action model proposes $N$ action chunks and a trained residual
adds $n_e$ edits bounded by the authority $\editScale$; the critic ranks all of
them and its $\arg\max$ is executed, so the residual only ever supplies
candidates. When the operator takes over, that single event is routed to three
structurally different places: the residual actor, the critic's targets, and the
authority bound on the residual itself.}
\label{fig:system}
\vspace{-2mm}
\end{figure*}
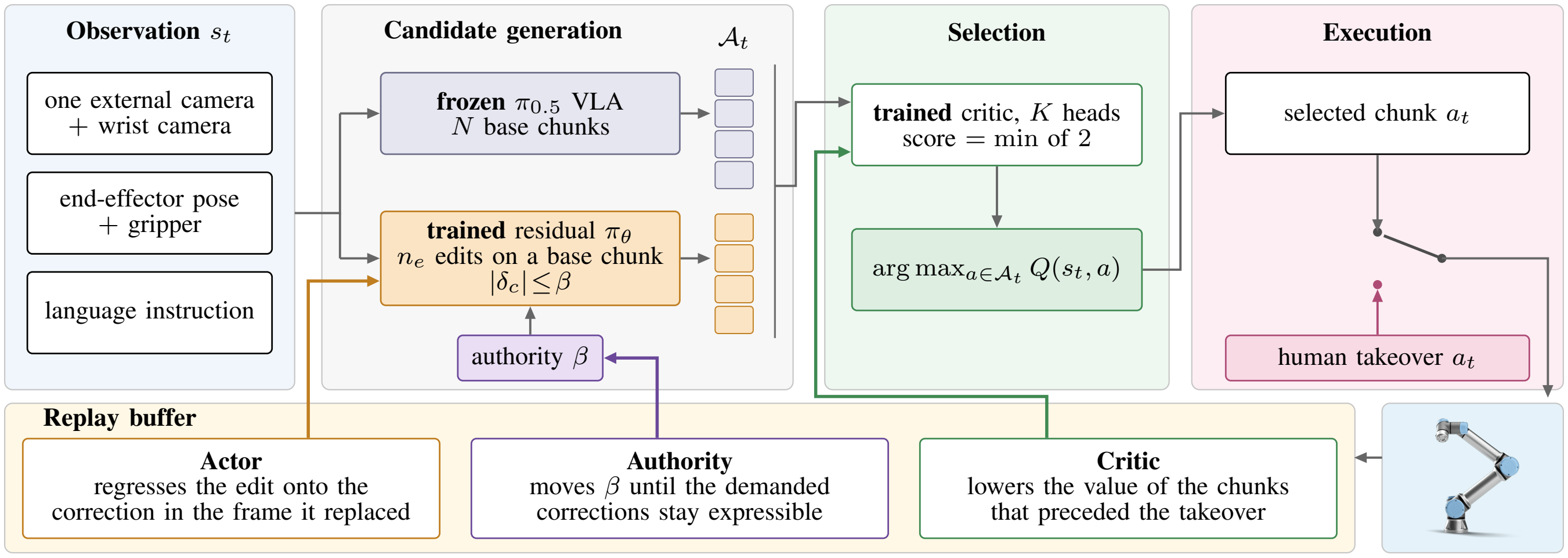

Pretrained vision--language--action (VLA) models~\cite{pi05} provide useful behavioral
priors for manipulation, yet adapting them to reliable execution in a target environment remains
challenging. Online reinforcement learning (RL) offers a route to improving task
performance~\cite{dong2026expoft}, but updating a large VLA adds training costs to those
of inference. We study human-assisted adaptation in a setting where VLA inference and
online learning share a single GPU. After task-specific supervised initialization, we
hold the VLA fixed and learn a residual actor and critic, retaining the base model as a
source of action proposals throughout adaptation.

Human interventions supply corrective behavior when autonomous execution becomes unreliable~\cite{spencer2020interventions}, and prior work has incorporated such feedback into residual learning over frozen base policies~\cite{liu2026hilresrl}. In candidate-based action
editing~\cite{dong2026expoft}, the residual proposes bounded edits to the VLA's action chunks and the critic selects among the original and edited candidates. Using a human correction to train the residual in this setting raises two difficulties. First, the correction may lie outside the range the residual is permitted to reach around the corresponding base proposal, so it cannot simply be imitated. Second, a frozen VLA is still stochastic and can produce different action samples for the same observation, so a correction is meaningful only relative to the specific proposal it replaced, and supervision must remain tied to that proposal.

A takeover also carries information about the actions that led up to it. Under sparse terminal rewards, autonomous actions taken just before an intervention can receive credit for the success the human subsequently produced, even when those actions were the reason an intervention was needed. A Preference calibrated Actor-Critic Training framework (PACT) addresses this problem through intervention-derived preferences that calibrate critic targets and guide actor learning~\cite{liu2026pact}. In candidate-based residual adaptation such value errors matter directly, because the critic's estimates determine which base or edited candidate is executed.

With corrective behavior supervised and action values calibrated, one quantity remains to be chosen by hand: how far the residual may move a base action, referred to here as its authority. An overly restrictive bound excludes necessary corrections; an overly permissive one admits substantial departures from the base behavior. Human interventions are direct evidence of how large the needed corrections are, which motivates using them not only for residual learning and credit assignment but also to set the bound on the residual itself.

This paper presents a framework that routes each intervention to all three places. Its first component, Dual-Channel Human Intervention Learning (DC-HIL), couples feasible residual supervision with pre-takeover credit assignment. The actor channel expresses each correction relative to the base proposal it replaced and projects it into the residual's currently admissible range; supervision is restricted to the coordinates the operator authored, with live intervention samples weighted by a critic-derived preference. The critic channel adapts PACT's target correction to a fixed pre-intervention window, comparing the rejected proposal with its human-corrected counterpart to identify value estimates that contradict the operator's preference. The two channels act on complementary parts of the decision: which corrections are available for selection, and how the candidates are ranked.

The second component, Variable Residual Authority (VRA), learns the authority bound from how far the operator's corrections have to reach. The bound is updated during training and determines how far an edited candidate may deviate from its base proposal; its stationary point is a quantile of the operator's own demand, so it settles where a chosen fraction of corrections still exceeds it. Because rescaling the residual also rescales the differential entropy of the action distribution, the entropy target is adjusted together with the learned bound. The framework therefore adapts through the residual actor, the critic, and the correction bound, without updating the VLA online or adding a separate preference gate or progress model.

The evaluation asks whether these mechanisms improve autonomous manipulation under a shared computational budget. On real-robot picking, pressing, and insertion tasks, it measures autonomous task success and examines the contributions of residual supervision, pre-takeover credit assignment, and the variable correction bound.

\section{Related Work}
\label{sec:related_work}

\par\noindent\textbf{Online RL adaptation of pretrained manipulation policies:} EXPO-FT~\cite{dong2026expoft} combines bounded edits to VLA action chunks with
Q-ensemble selection over base and edited candidates, while updating the VLA.
ConRFT~\cite{chen2025conrft} updates a consistency action head with frozen visual
encoders and Transformer backbone; HABC~\cite{fang2026habc} updates the VLA through
advantage-weighted flow matching. We keep the base VLA frozen throughout online
adaptation and train the residual actor and critic.
HiL-ResRL~\cite{liu2026hilresrl} learns scaled residuals over a frozen base with online
human intervention, while ResFiT~\cite{ankile2025resfit} learns residuals without
online intervention. SC-VLA~\cite{liu2026selfcorrectingvla} supplies a residual policy
with predicted progress and state changes and uses these predictions to construct
dense guidance rewards.

\par\noindent\textbf{The authority of the residual:} Policy Decorator~\cite{yuan2024policydecorator} and DAWN~\cite{ma2026dawn} use a fixed
action-residual scale. Policy Decorator shows that the bound affects learning
efficiency and final performance. ZPRL~\cite{yu2026zprl} studies the corresponding
scale of residual perturbations in a bottleneck latent space.
ViTaR~\cite{wang2026vitar} continuously scales bounded residuals using visuotactile
observations. CHEQ and its robotic-polishing extension~\cite{cramer2024cheq,cramer2025cheqing}
adapt the mixture of a control prior and an RL policy using critic-ensemble
uncertainty. Dodeja et al.~\cite{dodeja2025uncertaintyresidual} use base-policy
uncertainty to switch between the base action and the base-plus-residual action.
Our VRA uses the magnitudes of human corrections to learn the residual bound.

\par\noindent\textbf{Learning from intervention data:} HIL-SERL~\cite{luo2025precise} adds executed human corrections to replay for off-policy
RL. AIM~\cite{cai2025aim} trains on corrective demonstrations under robot-gated
intervention.
RaC~\cite{hu2025rac} structures takeovers into recovery followed by correction and
uses the resulting data for imitation learning. SIRIUS~\cite{liu2023sirius} upweights
intervention samples and downweights pre-intervention samples in behavioral cloning.

\par\noindent\textbf{Adaptive actor supervision:} OHP-RL~\cite{mo2026ohprl} learns a state-dependent gate for a pairwise actor loss,
with sigmoid targets formed from critic comparisons between human actions and
actions sampled from the current policy. SPReD~\cite{zhu2025spred} directly weights
behavioral cloning using uncertainty-aware critic comparisons between demonstrations
and the current policy. SiLRI~\cite{zhao2025silri} constrains deviation from a learned
human policy using state-wise Lagrange multipliers. E2HiL~\cite{deng2026e2hil} selects
actor-update samples according to their estimated influence on policy entropy.
Our actor regresses onto human corrections projected into the residual's executable
range and weights intervention samples using preferences derived from the existing
critic.

\par\noindent\textbf{Critic-side temporal credit assignment:} RLIF~\cite{luo2024rlif} assigns a negative reward to the transition immediately
preceding intervention. HABC~\cite{fang2026habc} restricts episode-outcome supervision
for viability learning to the final autonomous suffix in intervention-containing
episodes. 
PACT~\cite{liu2026pact} uses intervention-derived preferences to supervise the actor and correct critic targets. We build on this credit-assignment perspective for adaptation with a frozen VLA, where a residual actor proposes bounded edits to sampled action chunks and a critic selects among base and edited candidates. This setting motivates supervision tied to the corresponding base proposal and projected into the admissible residual range. We instantiate the critic correction with a fixed pre-intervention window and learn the residual bound from intervention demand.

\section{Problem Setup}
\label{sec:problem_setup}

We consider real-robot manipulation as an episodic decision process whose reward is one
when the episode succeeds and zero otherwise. The observation $s_t$ comprises a front camera view, a wrist view, the end-effector
pose, the gripper state, and a fixed language instruction. A pretrained chunked
vision--language--action policy $\basepolicy$ is available and is held frozen
throughout: its weights never receive a gradient, which is what keeps online training
inside a single GPU.

\par\noindent\textbf{Decision-time architecture:} At each decision $\basepolicy$ samples $N$ candidate action chunks
$b^{(1)},\dots,b^{(N)}$. A residual actor $\pi_\theta$ emits $n_e$ bounded edits, and a
$K$-head critic ensemble scores the union:
\begin{align}
  u^{(j)} &\sim \pi_\theta(\cdot \mid s_t, b^{(j)}), \quad
  \delta^{(j)} = \editScale\, M \odot u^{(j)}, \\
  \mathcal{A}_t &= \{b^{(i)}\}_{i\le N} \cup \{b^{(j)} + \delta^{(j)}\}_{j\le n_e}, \\
  a_t &= \arg\max_{a \in \mathcal{A}_t}\ \textstyle\min_{k \in \mathcal{K}_t} \bar{Q}_k(s_t, a) ,
  \label{eq:otf}
\end{align}
where $u = \tanh(\mu + \sigma\varepsilon)$, $M$ masks the coordinates that reach the
robot, $\editScale$ is the residual \emph{authority}, and $\mathcal{K}_t$ is a random
subset of two of the $K$ heads reduced with the minimum~\cite{chen2021redq}. Fig.~\ref{fig:system} shows the
resulting flow.

\par\noindent\textbf{Bootstrapping:} The reward is sparse, so an executed chunk is one transition carrying one reward and
nothing is aggregated across its steps. The ordinary target is
\begin{equation}
  y^{\mathrm{TD}}_t = r_t + \gamma^{R} m_t
    \min_{k \in \mathcal{K}'_t} \bar{Q}_k(s_{t+1}, a_{t+1}),
  \label{eq:td}
\end{equation}
discounted by the $R$ steps the chunk occupies with $\gamma = 0.99$, with $m_t$ zero at a
terminal step and $\mathcal{K}'_t$ drawn independently of $\mathcal{K}_t$. The bootstrap
action $a_{t+1}$ comes from a candidate set at $s_{t+1}$ by the same $\arg\max$
as~\eqref{eq:otf} rather than from sampling $\pi_\theta$, so the backup and the rollout
evaluate the same policy. This target is EXPO-FT's and is inherited unchanged.
\par\noindent\textbf{Semantics of the authority bound:} $\editScale$ bounds, per coordinate, how far an edited candidate may deviate from
\emph{its own} base candidate, so that $|\delta^{(j)}_c| \le \editScale$ at every active
coordinate $c$. Coordinates are the robot's normalised command, six Cartesian
velocities and one gripper velocity each in $[-1,1]$, so $\editScale = 0.2$ is a fifth
of that range.

\par\noindent\textbf{Shapes:} The base emits chunks of length $H = 16$, of which $R = 8$ execute and are read by every
loss; the residual emits $Rd = 56$ outputs, of which rotation masking leaves
$D_{\mathrm{act}} = 32$ that reach the robot. Entropy is accounted over
$D_{\mathrm{act}}$, giving the target
$\mathcal{H}^{\star} = -D_{\mathrm{act}}/2 + D_{\mathrm{act}}\log\editScale$.

\par\noindent\textbf{Human intervention:} During training an operator may take over at any timestep through a 6-DoF
SpaceMouse. A takeover replaces the arm and the gripper together, and authorship is recorded
per coordinate rather than per timestep so that what the robot cannot move is excluded:
the stored mask is the intersection of the coordinates the operator authored with the
coordinates the task exposes, which on this cell leaves translation and the gripper. A
takeover also displaces a specific robot proposal, and that proposal is recorded
alongside it, which is what turns an intervention into a comparison rather than a
demonstration.

\par\noindent\textbf{Endpoints:} One quantity defines success for this problem: autonomous task success, measured with
the operator disconnected, which is the only condition under which a number is
comparable across methods. Intervention rate is reported alongside it as a record of how
training proceeded, but it is deliberately not an optimisation target: how readily an
operator takes over is a property of that operator, and we do not attribute it to the
algorithm.

\begin{table}[t]
  \centering
  \caption{Core notation.}
  \label{tab:notation}
  \begin{tabular}{@{}ll@{}}
    \toprule
    Symbol & Meaning \\
    \midrule
    $\basepolicy$ & frozen chunked base VLA policy \\
    $\pi_\theta$ & trainable residual actor \\
    $Q_\phi,\ \bar{Q},\ \hat{Q}$ & critic ensemble, its target, its online mean \\
    $N,\ n_e$ & base candidates, residual edits per decision \\
    $H,\ R$ & base chunk length (16), executed steps (8) \\
    $D_{\mathrm{act}}$ & residual coordinates reaching the robot (32 of 56) \\
    $\editScale$ & residual authority bound \\
    \bottomrule
  \end{tabular}
\end{table}

\section{Method}
\label{sec:method}
\subsection{Dual-Channel Human Intervention Learning (DC-HIL)}
\label{sec:method:dcil}

Under~\eqref{eq:otf} what reaches the robot is fixed by the candidate pool and by the
critic's ranking of it, and the base is frozen. A takeover therefore admits two explanations.
Either the action the
operator wanted was never proposed, or it was proposed and ranked below another. DC-HIL
puts one mechanism at each site: the \emph{residual actor}, which decides what to propose
at the state the operator took over, and the \emph{critic}, which decides which earlier
autonomous actions are blamed for arriving there. They update different objects, the actor
channel writing to the residual's parameters and the critic channel to the bootstrap
targets, and ordinary TD and SAC~\cite{haarnoja2018sac} remain active throughout.

What can be carried over from prior work differs by site. A preference term written for a
policy does not define a target for a bounded edit to a proposal that the frozen
$\basepolicy$ redraws at every query. The base frame of~\eqref{eq:frames} and the
projection of~\eqref{eq:frs-target} define such a target. A correction to bootstrap targets asks only for a TD learner, and under~\eqref{eq:otf} it
reaches the robot with no actor in between, since the critic is the policy at execution time.

\par\noindent\textbf{Supervision provenance and reference frames:} Intervention data is not homogeneous. We partition replay rows into three populations:
\begin{itemize}[\setlength{\labelindent}{0pt}%
  \setlabelwidth{\textbf{A.}}%
  \setlength{\labelsep}{0.6em}%
  \setlength{\topsep}{4pt plus 1pt minus 1pt}%
  \setlength{\itemsep}{2pt plus 0.5pt minus 0.5pt}]
  \raggedright
  \item[\textbf{A.}] \textbf{Live intervention:} the operator overrode the policy, and the robot's own
  proposal at that instant is recorded, so the row is anchored.
  \item[\textbf{B.}] \textbf{Seeded demonstration:} clean human data, but it displaced no robot proposal,
  so it carries no anchor.
  \item[\textbf{C.}] \textbf{Everything else:} every row that is neither. The case that matters is the
  back-patched one, autonomous but flagged because its chunk was later overridden, and
  so both contaminated and unanchored.
\end{itemize}
Only \textbf{A} and \textbf{B} are ever drawn by the auxiliary sampler.

Authorship is recorded \emph{per coordinate}: we write
$W_i \in \{0,1\}^{Rd}$ for the coordinates the operator authored in row $i$. The base
frame is population-specific, because $\basepolicy$ is stochastic and freezing its
weights does not make two samples agree:
\begin{equation}
  b_i =
  \begin{cases}
    a_i^{\text{own}} - \delta_i^{\text{hist}}, & i \in \text{A},\\[2pt]
    \text{cached } \basepolicy \text{ candidate}, & i \in \text{B}.
  \end{cases}
  \label{eq:frames}
\end{equation}

\begin{algorithm}[t]
\scriptsize
\caption{Population assignment and base frame}
\label{alg:populations}
\KwIn{replay row $i$, authorship mask $W_i$, own proposal $a_i^{\mathrm{own}}$}
\KwOut{population label, base frame $b_i$, auxiliary weight $w_i$}
\tcp{on insert of a row}
\uIf{$W_i \neq 0$ \textnormal{\textbf{and}} $a_i^{\mathrm{own}}$ \textnormal{was recorded}}{
  label $\leftarrow$ \textbf{A}, live intervention\;
  $b_i \leftarrow a_i^{\mathrm{own}} - \delta_i^{\mathrm{hist}}$\;
  $w_i \leftarrow \hilConfidence_i$ \tcp*{Eq.~\eqref{eq:rho}}
}
\uElseIf{$i$ \textnormal{comes from the seeded demonstrations}}{
  label $\leftarrow$ \textbf{B}, demonstration\;
  $b_i \leftarrow$ cached $\basepolicy$ candidate\;
  $w_i \leftarrow 1$\;
}
\Else{
  label $\leftarrow$ \textbf{C}; never drawn by the sampler\;
}
\tcp{at every intervention onset $h$}
\ForEach{$t \in [\,h-H+1,\ h-1\,]$}{
  mark row $t$ as part of an overridden chunk\;
}
\tcp{flagged but autonomous: population \textbf{C}}
\end{algorithm}

\par\noindent\textbf{Actor channel with feasible residual supervision:} Because the trainable actor produces a bounded residual, human actions are expressed as corrections relative to the associated base proposal. For live interventions, this proposal is recovered from the recorded autonomous action and its historical residual; the correction is then projected into the current admissible range and supervised only on human-authored coordinates.
The first channel regresses the residual onto the human correction, projected into what
the residual can physically emit. With $u_i \sim \pi_\theta$ a fresh sample, squashed
as in Sec.~\ref{sec:problem_setup},
\begin{align}
  \tilde{\delta}_i &= \editScale\, M \odot u_i, \\
  \delta^{*}_i &= W_i \odot \mathrm{clip}\!\left(a^{H}_i - b_i,\ \pm\editScale\right),
  \label{eq:frs-target}
\end{align}
with per-row error $e_i = \sum_j W_{ij}(\tilde{\delta}_{ij} - \delta^{*}_{ij})^2$. Live
rows carry a weight:
\begin{align}
  \hilConfidence_i &= \sigma\!\left(\kappa_t\,\Delta Q_i\right), \quad
  \Delta Q_i = \hat{Q}(s_i, a^{H,\mathrm{cf}}_i) - \hat{Q}(s_i, a^{\mathrm{own}}_i),
  \label{eq:rho} \\
  \kappa_t &= \min\!\left(
    \frac{\lambda}{\widehat{\mathrm{RMS}}(\Delta Q)},\ \kappa_{\max}
  \right),
  \label{eq:kappa}
\end{align}
where $a^{H,\mathrm{cf}}$ substitutes the operator's authored coordinates into the
robot's own chunk, $\hat{Q}$ is the mean over the online ensemble,
$\widehat{\mathrm{RMS}}$ is a running estimate of the gap scale, and $\lambda$ is the
logit assigned to a gap of one RMS unit. Execution instead takes the minimum over two
sampled target heads, and \eqref{eq:acf} the minimum over the full target ensemble. Populations A and B are
averaged independently, so the more numerous source in a batch cannot dilute the other.

$\hilConfidence$ answers a local question at each row: on the critic's current scale,
how much should this row weigh in the regression. It scales the contribution: at any $\hilConfidence > 0$ the per-row optimum is still $\delta^{*}_i$. Two
properties follow from that construction. First, $\hilConfidence$ is an
\emph{adaptive critic preference}: $\kappa_t$ expresses $\Delta Q$ in units of its own
recent magnitude, so $\hilConfidence$ ranks a row against the gaps the critic has seen
lately rather than against a fixed scale, with $\lambda$ setting the width of that
ranking. Second, $\Delta Q$ is read from the critic the channel is meant to improve, so
$\hilConfidence$ concentrates the regression in proportion to how well that critic orders
actions within a state. Where the ordering carries no signal, $\kappa_t$ still
normalises the magnitude of the
gaps but nothing normalises their reliability, so $\hilConfidence$ can vary across rows
that it is not in fact ranking.

\begin{algorithm}[t]
\scriptsize
\caption{Actor channel: feasible residual supervision}
\label{alg:actor}
\KwIn{batch $\mathcal{B}$ of \textbf{A}/\textbf{B} rows, authority $\editScale$, scale $\kappa_t$}
\KwOut{one auxiliary gradient step on $\theta$, taken after the SAC step}
\ForEach{$i \in \mathcal{B}$}{
  $u_i \sim \pi_\theta(\cdot \mid s_i, b_i)$; \quad
    $\tilde{\delta}_i \leftarrow \editScale\, M \odot u_i$\;
  $\delta^{*}_i \leftarrow W_i \odot \mathrm{clip}(a^{H}_i - b_i,\ \pm\editScale)$\;
  $e_i \leftarrow \sum_j W_{ij}\,(\tilde{\delta}_{ij} - \delta^{*}_{ij})^2$\;
  \uIf{$i \in \textbf{A}$}{
    $\Delta Q_i \leftarrow \hat{Q}(s_i, a^{H,\mathrm{cf}}_i) - \hat{Q}(s_i, a^{\mathrm{own}}_i)$\;
    $w_i \leftarrow \sigma(\kappa_t\,\Delta Q_i)$\;
  }
  \Else{
    $w_i \leftarrow 1$ \tcp*{no anchor to score against}
  }
}
\tcp{$P$: the populations present in $\mathcal{B}$, averaged apart}
$\mathcal{L}_{\mathrm{res}} \leftarrow
  \mathrm{avg}_{p \in P}\ \mathrm{mean}_{i \in p}\, w_i e_i$\;
$\kappa_{t+1} \leftarrow
  \min\!\big(\lambda / \widehat{\mathrm{RMS}}(\Delta Q),\ \kappa_{\max}\big)$\;
\end{algorithm}

\par\noindent\textbf{Critic channel: pre-takeover credit assignment:} The second channel adapts PACT's~\cite{liu2026pact} counterfactual advantage. Two of its
parts do not carry over: an actor term defined on policy actions, which a bounded
residual cannot express, and a learned progress model, whose role the chunk length
already serves. It lowers the bootstrap target of \emph{earlier autonomous} rows that led
into a takeover at onset $h$, over a fixed precursor window $[h-W,\,h-C]$:
\begin{align}
  \omega(t) &= \exp\!\left(-\beta_p \frac{(h-C) - t}{W - C}\right), \\
  A^{\mathrm{cf}}(h) &= \left[\ \bar{Q}^{\min}(s_h, a_h^{-}) - \bar{Q}^{\min}(s_h, a_h^{+})\ \right]_{+},
  \label{eq:acf}
\end{align}
with $a_h^{-}$ the exact rejected proposal and $a_h^{+} = W_h \odot a^{H}_h + (1-W_h)
\odot a_h^{-}$ its minimal human counterfactual: the two differ only in the
coordinates the operator authored. The correction is one-sided, clipped, and subtracted
from the ordinary TD target:
\begin{equation}
  \tilde{y}_t = y_t^{\mathrm{TD}} -
  \mathrm{clip}\!\left(\lambda_{cf}\,\omega(t)\,A^{\mathrm{cf}}(h(t)),\ 0,\ c\right).
  \label{eq:ptca}
\end{equation}
Only rows whose own chunk is autonomous throughout are eligible, overlapping windows
are resolved first-wins, and $\lambda_{cf}$ anneals from $0.25$ to $1.0$ over the first
$16$ live pairs. Both legs of \eqref{eq:acf} are scored with the same target
parameters and the full ensemble, so the gap is a pure action effect. Like
$\hilConfidence$, $A^{\mathrm{cf}}$ is a functional of the critic it corrects.

The anchor $a_h^{-}$ is consumed by the critic and never sent to the robot. Projecting
it into the executable frame
displaces 24 of its 56 entries into a value the critic has never been trained on. We
therefore store the rejected proposal unmasked, in the critic's own space.

\subsection{Variable Residual Authority (VRA)}
\label{sec:method:ara}

\begin{figure}[t]
\centering
\begin{tikzpicture}[
  x=1mm, y=1mm,
  panel/.style={rounded corners=2.5pt, draw=black!22, line width=0.4pt},
  ptitle/.style={font=\bfseries\footnotesize, align=center},
  box/.style={draw, rounded corners=1.6pt, align=center, inner sep=3pt,
              font=\footnotesize, line width=0.5pt},
  flow/.style={-{Triangle[length=4pt,width=3pt]}, line width=0.7pt, black!60},
  fb/.style={-{Triangle[length=4pt,width=3pt]}, line width=0.7pt,
             densely dashed, cAraE},
  tag/.style={font=\footnotesize, inner sep=1.2pt, text=black!80}
]
\fill[cAra!30, panel] (0,2.5) rectangle (71,37);
\node[ptitle] at (35.5,33.8) {Setting the authority};
 
\node[box, fill=cHum, draw=cHumE, minimum width=32mm, minimum height=9mm]
  (dem) at (19,26)
  {live interventions\\[-1pt] demand $\Delta_j = |a^{H}_j - b_j|$};
\node[box, fill=cAra, draw=cAraE, minimum width=22mm, minimum height=9mm]
  (frac) at (53,26)
  {how often $\Delta_j$\\[-1pt] exceeds $\editScale$};
\node[box, fill=cAra, draw=cAraE, minimum width=36mm, minimum height=7.5mm]
  (upd) at (33,11.5)
  {$\log\editScale \leftarrow$ plain SGD, clipped};
 
\draw[flow] (dem.east) -- (frac.west);
\draw[flow] (46.5,21.5) -- (46.5,15.25);
\node[tag, anchor=east, font=\footnotesize\boldmath] at (44.7,18.4)
  {$q - \Pr[\Delta > \editScale]$};
\draw[fb] (upd.east) -- (68.5,11.5) -- (68.5,26) -- (frac.east);
\node[tag, anchor=east, text=cAraE, font=\footnotesize] at (67.5,19.5)
  {$\boldsymbol{\editScale}$};
 
\node[tag, anchor=north, font=\footnotesize\bfseries\boldmath] at (35.5,6)
  {stationary at $\editScale^{\star} = \mathrm{Quantile}_{1-q}(\Delta)$};
\end{tikzpicture}
\caption{The authority objective: how often the operator's demand overruns the
authority in force is the only quantity it needs. The new authority re-enters
that comparison (dashed).}
\label{fig:ara}
\end{figure}
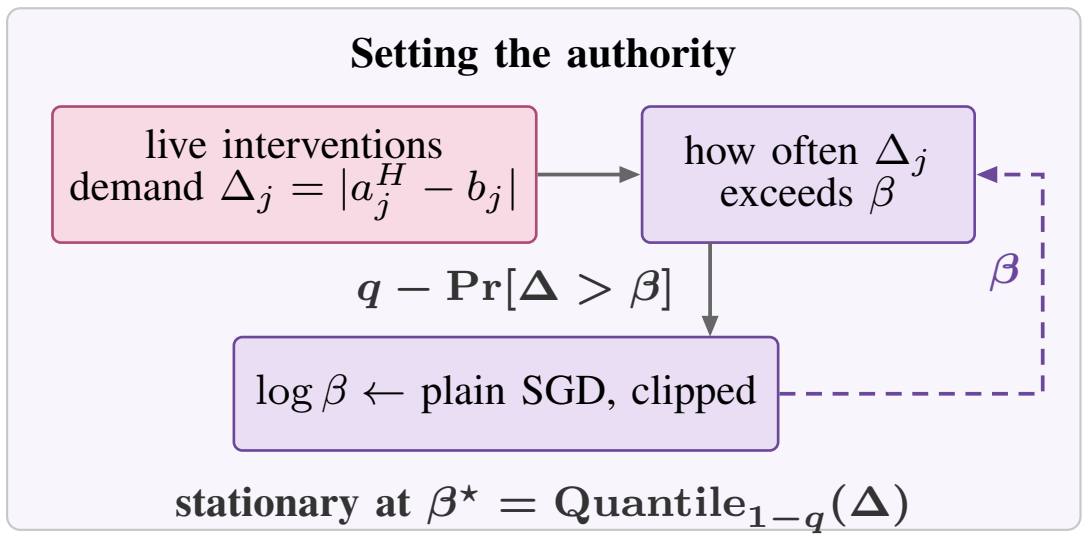

The authority $\editScale$ bounds how far the residual may move the base action, and is
normally a fixed per-task hyper-parameter. VRA makes it a learned log-parameterised
scalar, clipped to $[\editScale_{\min},\editScale_{\max}]$ at every use and updated by
plain SGD.

\par\noindent\textbf{The authority objective:} The bound is set by how often it binds. Writing $\Delta_j = |a^{H}_j - b_j|$ over authored coordinates and
$q$ for a target clipped fraction,
\begin{equation}
  \mathcal{L}^{\text{thr}}_{\editScale} =
  \frac{1}{|W|}\sum_{j \in W}\Big[\big(\Delta_j - \editScale\big)_{+} + q\,\editScale\Big],
  \label{eq:ara-thr}
\end{equation}
whose gradient is $\frac{1}{|W|}\sum_j\big(q - \mathbf{1}[\Delta_j > \editScale]\big)$
and whose stationary point, for a continuous demand, is the quantile
\begin{equation}
  \Pr\!\left[\Delta > \editScale^{\star}\right] = q
  \iff
  \editScale^{\star} = \mathrm{Quantile}_{1-q}(\Delta).
  \label{eq:ara-eq}
\end{equation}
The step it takes in $\log\editScale$ is bounded by $\editScale\max(q,1-q)$,
independent of the size of the demand, and $\Pr[\Delta>\editScale]$ is non-increasing in $\editScale$, so the update
moves $\editScale$ toward the quantile in expectation, not batch by batch. The gripper
command is discrete, so the demand carries atoms and \eqref{eq:ara-eq} is a subgradient
condition rather than an equality. At either bound no gradient reaches
$\log\editScale$, so an authority that arrives at one stays there.
Linearising the log-space recursion at
$\editScale^{\star}$ gives the multiplier $1-\eta\,\editScale^{\star 2} f(\editScale^{\star})$:
$q$ alone fixes the destination, and the rate has to be small enough not to step past
it. It is evaluated on population A only: seeded demonstrations sit close to
their own base, contribute no overflow and the full price, and would make the
equilibrium a function of how many demonstrations were seeded.

\par\noindent\textbf{Authority and entropy are coupled:} Scaling a density by $\editScale$ shifts its differential entropy by
$D_{\mathrm{act}}\log\editScale$. The log-probability handed to the temperature update
already uses the live authority, so a target fixed at initialisation drifts out of
alignment as $\editScale$ moves. We re-derive it as
$\mathcal{H}^{\star}_t = \mathcal{H}^{\star}_0
+ D_{\mathrm{act}}\log(\editScale_t/\editScale_0)$ from
$\mathcal{H}^{\star}_0 = -D_{\mathrm{act}}/2 + D_{\mathrm{act}}\log\editScale_0$, which keeps
$\mathcal{H} - \mathcal{H}^{\star}$ invariant to authority. Left unguarded, a drift from
$0.2$ to $0.6$ desynchronises the two by $32\log 3 \approx 35$ nats, half the scale
of the target itself, with no error raised anywhere.

\begin{algorithm}[t]
\scriptsize
\caption{Variable residual authority}
\label{alg:ara}
\KwIn{$\log\editScale_t$, batch of \textbf{A} rows, learning rate $\eta$}
\KwOut{$\editScale_{t+1}$ and the re-derived entropy target}
$\editScale \leftarrow
  \mathrm{clip}(\exp(\log\editScale_t),\ \editScale_{\min},\ \editScale_{\max})$\;
$\mathcal{L} \leftarrow |W|^{-1}\!\sum_{j \in W}
  \big[(\Delta_j - \editScale)_{+} + q\,\editScale\big]$\;
\tcp{stationary at $\editScale^{\star} = \mathrm{Quantile}_{1-q}(\Delta)$}
$\log\editScale_{t+1} \leftarrow
  \log\editScale_t - \eta\,\partial\mathcal{L}/\partial\log\editScale$\;
$\mathcal{H}^{\star}_{t+1} \leftarrow \mathcal{H}^{\star}_0
  + D_{\mathrm{act}}\log(\editScale_{t+1}/\editScale_0)$\;
\tcp{without the last line, $\mathcal{H}-\mathcal{H}^{\star}$ drifts with $\editScale$}
\end{algorithm}

\section{Experimental Protocol}
\label{sec:protocol}

\begin{table}[t]
  \centering
  \caption{Configuration shared by every run.}
  \label{tab:config}
  \scriptsize
  \setlength{\tabcolsep}{4pt}
  \begin{tabular}{@{}lll@{}}
    \toprule
     & Real robot & Simulator \\
    \midrule
    Arm            & UR5e             & robosuite , Panda \\
    Cameras        & front + wrist    & front + wrist, rendered \\
    Control        & \multicolumn{2}{l}{Cartesian position control~\cite{scherzinger2017fdcc}, $10$\,Hz, no rotation} \\
    Residual on    & \multicolumn{2}{l}{translation + gripper, $4$ of $7$} \\
    Base policy    & \multicolumn{2}{l}{$\basepolicy$, SFT per task, then frozen} \\
    Demonstrations & \multicolumn{2}{l}{$15$ per task} \\
    Intervention   & 3Dconnexion SpaceMouse Compact \\
    Learner host   & \multicolumn{2}{l}{AMD Ryzen Threadripper 9970X, $256$\,GB RAM} \\
    Learner GPU    & \multicolumn{2}{l}{one NVIDIA RTX PRO 6000 Blackwell, $96$\,GB} \\
    Candidates     & \multicolumn{2}{l}{$N{=}8$ base, $n_e{=}8$ edits, $K{=}10$ critic heads} \\
    \bottomrule
  \end{tabular}
\end{table}

\begin{figure}[t]
\centering
\begin{minipage}[b]{0.315\columnwidth}
  \centering
  \includegraphics[height=35mm]{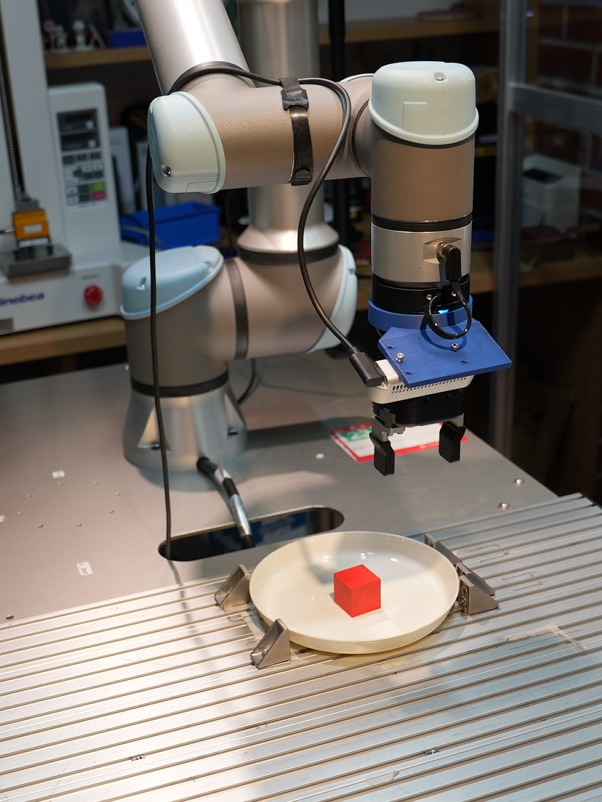}\\[2pt]
  {\footnotesize (a)}
\end{minipage}\hfill
\begin{minipage}[b]{0.315\columnwidth}
  \centering
  \includegraphics[height=35mm]{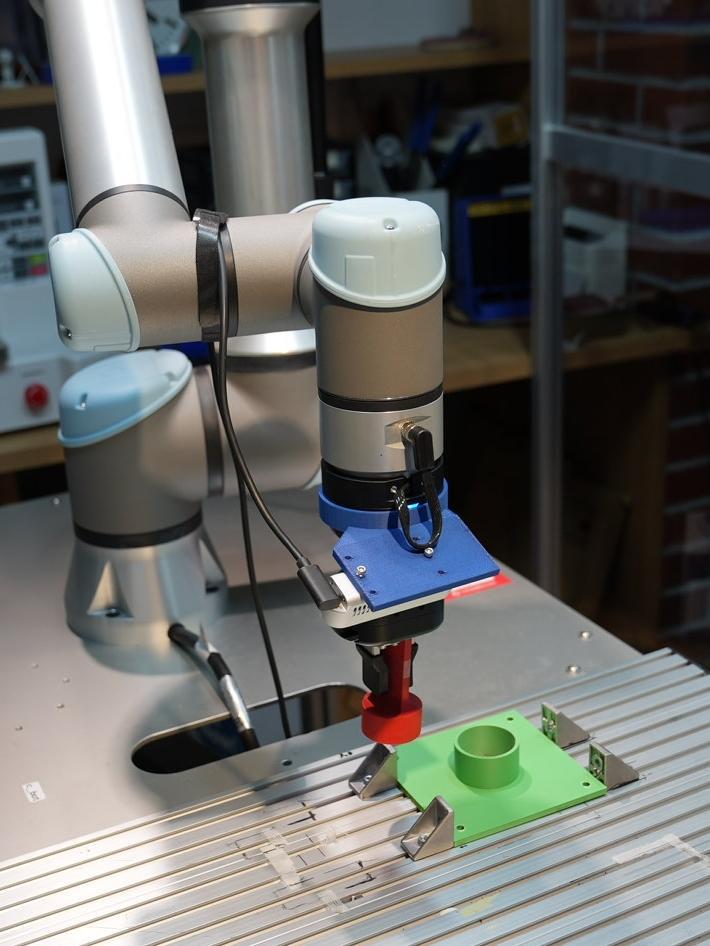}\\[2pt]
  {\footnotesize (b)}
\end{minipage}\hfill
\begin{minipage}[b]{0.315\columnwidth}
  \centering
  \includegraphics[height=35mm]{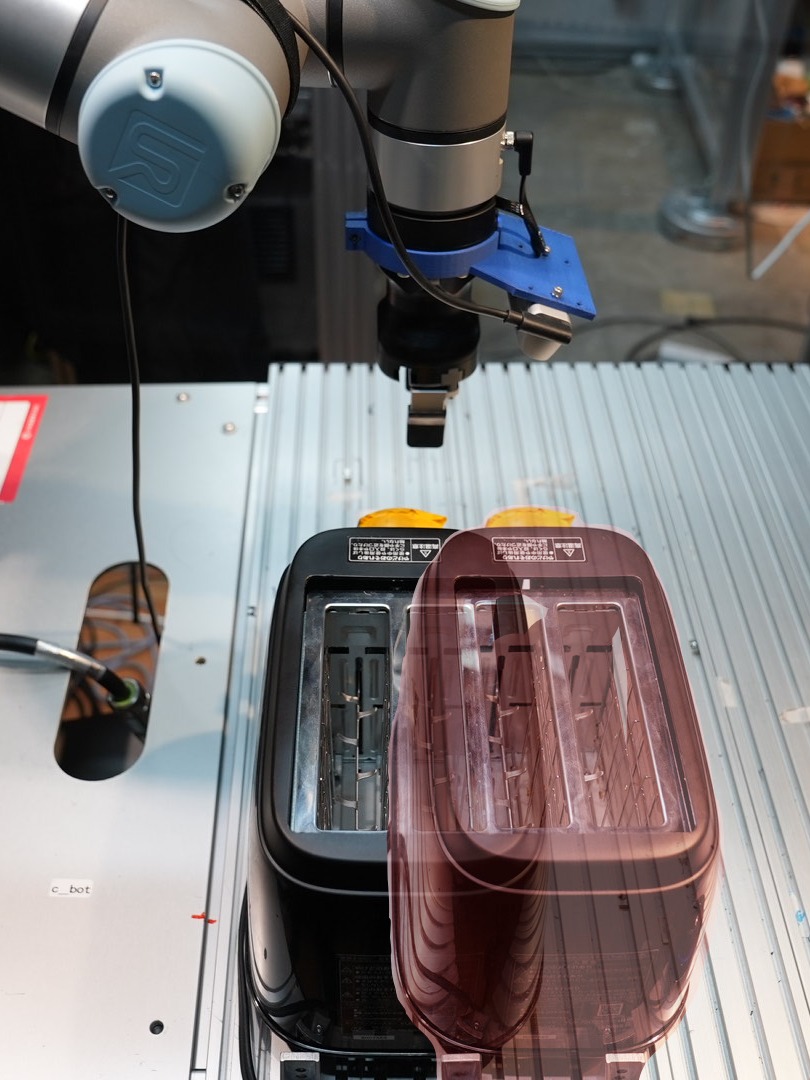}\\[2pt]
  {\footnotesize (c)}
\end{minipage}
\caption{The three tasks as set up in the cell: (a)~\emph{Cube Pick},
(b)~\emph{Peg Insertion}, and (c)~\emph{Lever Press}, showing both the black position the
demonstrations were collected at and the red one the toaster was moved to. In
all three the wrist carries the second camera and the parallel gripper, and the
operator's corrections reach the same command stream as the policy's, through a
SpaceMouse.}
\label{fig:setup}
\end{figure}

\par\noindent\textbf{Real-Robot Platform:} All real-robot experiments run on one UR5e robot, commanded in Cartesian position at
$10$\,Hz with rotation disabled at the controller, so the arm is driven in translation
and the gripper only. Two RealSense cameras provide a front and a wrist view, and a
SpaceMouse carries the operator's interventions. The learner runs on a single
GPU. Table~\ref{tab:config} summarizes the real-robot and simulator configurations.

\par\noindent\textbf{Simulator:} Simulation runs in MuJoCo through robosuite with a Panda arm.
The arm uses operational-space control at $10$\,Hz with rotation disabled.
Observations include $320\times180$ RGB images from external and wrist cameras,
end-effector pose, and gripper position.

\par\noindent\textbf{Tasks:} Three real tasks are reported, all inside a workspace box of roughly
$24\times23\times11$\,cm.

\emph{Cube Pick} is a pick of a printed cube with a side length of $30$\,mm.
Its initial position varies within a circular dish of diameter $80$\,mm,
and episodes are capped at $80$ steps.

\emph{Peg Insertion} inserts a held peg into its hole, the one contact-rich task of
the three, with a cap of $200$ steps.
The peg diameter is $40$\,mm and the hole diameter is $40.4$\,mm.
The base height is $20$\,mm and the hole depth is $30$\,mm.

\emph{Lever Press} presses a toaster lever down and returns.
The lever has a semicircular pressing surface measuring $50.5\times25.5$\,mm.
To test recovery, the toaster was displaced laterally to the red
position in Fig.~\ref{fig:setup}c after demonstration collection. The base policy
succeeded at the original position but fails every episode at the displaced position,
used for all online training and evaluation.

The simulation task is robosuite's \emph{Lift}, a cube-picking task.
The cube position is sampled uniformly over a $10\times10$\,cm square on the table,
with fixed orientation. Episodes are capped at $200$ steps.

\begin{table}[t]
  \centering
  \caption{Residual Authority Settings}
  \label{tab:systems}
  \scriptsize
  \begin{tabular}{@{}lll@{}}
    \toprule
    Method & Authority & lr \\
    \midrule
    \basepolicy{}  & --      & --     \\
    EXPO-FT        & $0.2$; $1.0$ for Lever Press & --     \\
    DC-HIL         & $0.2$   & --     \\
    DC-HIL + VRA   & learned & $0.20$ \\
    \bottomrule
  \end{tabular}
\end{table}

\begin{table}[t]
  \centering
  \caption{Mechanism hyper-parameters.}
  \label{tab:hyper}
  \scriptsize
  \setlength{\tabcolsep}{3pt}
  \begin{tabular}{@{}lr@{\quad}lr@{\quad}lr@{}}
    \toprule
    \multicolumn{2}{@{}l}{Actor channel} &
    \multicolumn{2}{l}{Critic channel} &
    \multicolumn{2}{l@{}}{Authority} \\
    \midrule
    $\lambda$        & $3.0$  & $W$            & $16$   & $q$                 & $0.10$ \\
    $\kappa_{\max}$  & $40.0$ & $C$            & $8$    & $\editScale_0$      & $0.20$ \\
                     &        & $\beta_p$      & $3.0$  & $\editScale_{\min}$ & $0.02$ \\
                     &        & $c$            & $0.25$ & $\editScale_{\max}$ & $1.00$ \\
                     &        & $\lambda_{cf}$ & $0.25\!\to\!1.0$ & $\eta$ & $0.20$ \\
    \bottomrule
  \end{tabular}
\end{table}

\par\noindent\textbf{Compared Methods:} Table~\ref{tab:systems} summarizes the residual authority settings.
\basepolicy{} is the frozen base with no residual and no critic, so it
measures what supervised finetuning alone gives.
We use an EXPO-FT variant with a frozen VLA as the matched baseline.
It trains a residual policy at fixed authority with standard replay of intervention data.
DC-HIL + VRA is our proposed method.
It combines the actor and critic channels with learned residual authority.
DC-HIL removes VRA and fixes the authority to isolate the effect of VRA.
All systems keep the VLA frozen.
All residual methods collect human interventions during training.

\par\noindent\textbf{Training:} Each task has its own $\basepolicy$ checkpoint,
supervised-finetuned on $15$ teleoperated demonstrations of that task and frozen
thereafter.
Experiments use the settings in Table~\ref{tab:systems} and the shared hyperparameters
in Table~\ref{tab:hyper}. EXPO-FT had a low success rate on Lever Press at $\editScale=0.2$.
To test whether the residual authority was insufficient, we also trained EXPO-FT at
$\editScale=1.0$, the final value reached by DC-HIL + VRA.
We report training budgets of $4000$ environment
steps for Lever Press and $6000$ for Cube Pick and Peg Insertion, with the operator
present throughout, and three update rounds per episode of $20$ gradient steps each, so
$60$ per episode and about one per environment step, depending on episode length.
For Lever Press, we stopped training at $4000$ steps because EXPO-FT showed no further
improvement and DC-HIL + VRA had reached a reasonable success rate.

\begin{figure}[t]
  \centering
  \includegraphics[width=\columnwidth]{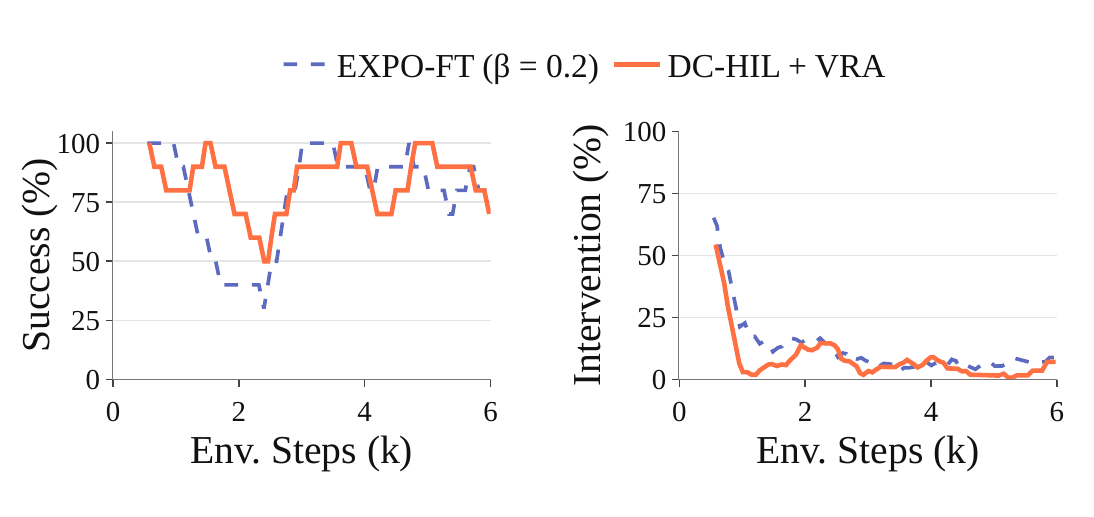}
  \vspace{-8mm}
  \caption{Cube Pick training dynamics versus environment steps.
  Both metrics use sliding windows of $10$ completed online episodes.
  Left: success rate, including human-assisted successes. Right: intervention steps
  divided by total online steps within the same window.
  The $15$ demonstrations collected before online training are excluded.}
  \label{fig:training-curves}
\end{figure}

Table~\ref{tab:all-training} summarizes replay data up to the reported training budgets.
The Cube Pick curves in Fig.~\ref{fig:training-curves} use sliding windows of $10$
completed online episodes and include human-assisted successes.
The $15$ demonstrations collected before online training are excluded from these
curves but included in the episode count and intervention-rate denominator of
Table~\ref{tab:all-training}.

\par\noindent\textbf{Evaluation:} All checkpoint evaluations are autonomous. The teleoperation device is disabled at the
server, so no correction can reach the robot, and the policy runs alone from reset to
verdict. Trained systems are evaluated at step $6000$ for Cube Pick and Peg Insertion
and step $4000$ for Lever Press.

For real-robot Cube Pick, success requires lifting the cube to a height of
$100$\,mm above the tabletop. For Peg Insertion, success requires at least
$10$\,mm of insertion. For Lever Press, success occurs when pressing the lever
engages its magnetic latch. In simulation, success requires lifting the cube until
its center is more than $4$\,cm above the tabletop.
Timeouts and safety stops are counted as failures.

\section{Results}
\label{sec:results}

The results are reported one task at a time, with
Table~\ref{tab:all-training} behind them recording the training run that produced
each. The frozen base is evaluated before any online training, and the authority
$\editScale$ in each table is the value the policy ran at in the evaluated
checkpoint.

\begin{table}[t]
  \centering
  \caption{Training Summary. EXPO-FT uses a frozen VLA.}
  \label{tab:all-training}
  \footnotesize
  \renewcommand{\arraystretch}{1.12}
  \setlength{\tabcolsep}{2pt}
  \begin{tabular*}{\columnwidth}{@{\extracolsep{\fill}}lrrrrrr@{}}
    \toprule
    \textbf{Method} & \textbf{Ep.} & \textbf{Env. Steps} & \textbf{Interv.}
      & \multicolumn{3}{c@{}}{\textbf{Authority} $\boldsymbol{\editScale}$} \\
    \cmidrule(l){5-7}
    & & & & \textbf{2k} & \textbf{4k} & \textbf{6k} \\
    \midrule
    \multicolumn{7}{@{}l}{\textbf{Cube Pick}} \\
    \quad EXPO-FT & 106 & 6000 & 11.7\% & 0.200 & 0.200 & 0.200 \\
    \quad DC-HIL & 93 & 6000 & 10.1\% & 0.200 & 0.200 & 0.200 \\
    \quad DC-HIL + VRA & 108 & 6000 & 8.4\% & 0.354 & 0.636 & 0.767 \\
    \midrule
    \multicolumn{7}{@{}l}{\textbf{Peg Insertion}} \\
    \quad EXPO-FT & 68 & 6000 & 4.1\% & 0.200 & 0.200 & 0.200 \\
    \quad DC-HIL + VRA & 67 & 6000 & 3.3\% & 0.279 & 0.733 & 0.738 \\
    \midrule
    \multicolumn{7}{@{}l}{\textbf{Lever Press}} \\
    \quad EXPO-FT, $\editScale{=}0.2$ & 65 & 4000 & 17.0\% & 0.200 & 0.200 & -- \\
    \quad EXPO-FT, $\editScale{=}1.0$ & 79 & 4000 & 21.9\% & 1.000 & 1.000 & -- \\
    \quad DC-HIL + VRA & 67 & 4000 & 19.5\% & 0.380 & 1.000 & -- \\
    \bottomrule
  \end{tabular*}
\end{table}

\begin{table}[t]
  \centering
  \caption{Cube Pick in simulation, env. step $6000$. EXPO-FT uses a frozen VLA.}
  \label{tab:all-sim}
  \footnotesize
  \renewcommand{\arraystretch}{1.12}
  \setlength{\tabcolsep}{2pt}
  \begin{tabular*}{\columnwidth}{@{\extracolsep{\fill}}lrrr@{}}
    \toprule
    \textbf{Method} & $\boldsymbol{\editScale}$ & \textbf{Succ.} & \textbf{Rate} \\
    \midrule
    \quad \basepolicy{} & -- & 3/30 & 0.100 \\
    \quad EXPO-FT & $0.200$ & 19/30 & 0.633 \\
    \quad DC-HIL & $0.200$ & 22/30 & 0.733 \\
    \quad DC-HIL + VRA & $0.5065$ & \textbf{25/30} & \textbf{0.833} \\
    \bottomrule
  \end{tabular*}
\end{table}

\begin{table}[t]
  \centering
  \caption{Cube Pick in the Real World, env. step $6000$. EXPO-FT uses a frozen VLA.}
  \label{tab:cube-ablation}
  \footnotesize
  \renewcommand{\arraystretch}{1.12}
  \setlength{\tabcolsep}{2pt}
  \begin{tabular*}{\columnwidth}{@{\extracolsep{\fill}}lrrr@{}}
    \toprule
    \textbf{Method} & $\boldsymbol{\editScale}$ & \textbf{Succ.} & \textbf{Rate} \\
    \midrule
    \quad \basepolicy{} & -- & 15/35 & 0.429 \\
    \quad EXPO-FT & $0.200$ & 12/35 & 0.343 \\
    \quad DC-HIL & $0.200$ & 20/35 & 0.571 \\
    \quad DC-HIL + VRA & $0.767$ & \textbf{23/35} & \textbf{0.657} \\
    \bottomrule
  \end{tabular*}
\end{table}

\begin{table}[t]
  \centering
  \caption{Peg Insertion in the Real World, env. step $6000$. EXPO-FT uses a frozen VLA.}
  \label{tab:peg-ablation}
  \footnotesize
  \renewcommand{\arraystretch}{1.12}
  \setlength{\tabcolsep}{2pt}
  \begin{tabular*}{\columnwidth}{@{\extracolsep{\fill}}lrrr@{}}
    \toprule
    \textbf{Method} & $\boldsymbol{\editScale}$ & \textbf{Succ.} & \textbf{Rate} \\
    \midrule
    \quad \basepolicy{} & -- & 0/30 & 0.000 \\
    \quad EXPO-FT & $0.200$ & 6/30 & 0.200 \\
    \quad DC-HIL + VRA & $0.7380$ & \textbf{24/30} & \textbf{0.800} \\
    \bottomrule
  \end{tabular*}
\end{table}

\begin{table}[t]
  \centering
  \caption{Lever Press in the Real World, env. step $4000$. EXPO-FT uses a frozen VLA.}
  \label{tab:lever-ablation}
  \footnotesize
  \renewcommand{\arraystretch}{1.12}
  \setlength{\tabcolsep}{2pt}
  \begin{tabular*}{\columnwidth}{@{\extracolsep{\fill}}lrrr@{}}
    \toprule
    \textbf{Method} & $\boldsymbol{\editScale}$ & \textbf{Succ.} & \textbf{Rate} \\
    \midrule
    \quad \basepolicy{} & -- & 0/30 & 0.000 \\
    \quad EXPO-FT & $0.200$ & 0/30 & 0.000 \\
    \quad EXPO-FT & $1.000$ & 2/30 & 0.067 \\
    \quad DC-HIL + VRA & $1.000$ & \textbf{21/30} & \textbf{0.700} \\
    \bottomrule
  \end{tabular*}
\end{table}

\subsection{Training Dynamics}

Following PACT~\cite{liu2026pact} and EXPO-FT~\cite{dong2026expoft},
Fig.~\ref{fig:training-curves} pairs training success with intervention rate
for Cube Pick. Intervention falls to $7.1\%$ for DC-HIL + VRA and $8.8\%$
for EXPO-FT in the final ten episodes. Training success ends at $70\%$ and
$80\%$, respectively, despite the higher autonomous success of DC-HIL + VRA
(Table~\ref{tab:cube-ablation}). Assisted training success therefore needs to
be read alongside intervention use and autonomous evaluation. These single-run
traces do not establish repeatable convergence rates.

\subsection{Simulator Outcomes}

A robosuite cube-pick scene, driven by the same learner and evaluated under the
same protocol, gives a fourth reading of the ladder.
Table~\ref{tab:all-sim} reports the step-$6000$ checkpoint over $30$ episodes
per system. Both DC-HIL variants have higher observed success rates than the
frozen \basepolicy{}, by $63.3$ percentage points at a fixed authority and $73.3$ at a
learned
one, and both exceed EXPO-FT, which replays interventions of its own ordinarily, by
$10.0$ and $20.0$ points, the latter at a learned authority of
$\editScale = 0.5065$. The observed ordering is EXPO-FT $<$ DC-HIL $<$ DC-HIL + VRA.

\subsection{Real-Robot Outcomes}

The Cube Pick is the one real task evaluated across the full ladder
(Table~\ref{tab:cube-ablation}), at $35$ autonomous episodes per system from the
step-$6000$ checkpoint. They order themselves EXPO-FT $12/35$, DC-HIL $20/35$ and
DC-HIL + VRA $23/35$, against the frozen \basepolicy{}'s $15/35$. This is the one
task of the three where the base policy already succeeds. DC-HIL improves the observed
success rate over EXPO-FT by $22.9$ points, and DC-HIL + VRA adds a
further $8.6$ points, for a total gain of $31.4$ points over EXPO-FT.

Peg Insertion (Table~\ref{tab:peg-ablation}) shows a larger observed gap.
The frozen \basepolicy{} inserts the peg in none of its $30$ episodes and EXPO-FT
reaches $6/30$ by step $6000$; DC-HIL + VRA reaches $24/30$, $+60.0$
points over EXPO-FT and $+80.0$ over the base.

The Lever Press (Table~\ref{tab:lever-ablation}) carries the one control that
separates the channels from the authority they end at. The toaster was displaced
after the demonstrations were collected and the frozen \basepolicy{} never finds
it again: $0/30$. EXPO-FT was evaluated twice there, the second time at
$\editScale = 1.0$, matched to the authority DC-HIL + VRA itself reached,
and it scores $0/30$ and $2/30$. At the matched budget of step $4000$
DC-HIL + VRA reaches $21/30$, $+63.3$ points over EXPO-FT. The higher success
rate therefore persists when both systems run at the same authority.

Across the three tasks DC-HIL + VRA has the highest observed success
rate in its table, with margins over the matched baseline of $+31.4$, $+60.0$ and, at
a matched budget, $+63.3$ points. The authority it reached differs by task, and on
the two where it stayed below the ceiling it settled inside its range rather than
against it.

\section{Conclusion}
\label{sec:limitations}

We presented DC-HIL and VRA for human-assisted adaptation of a frozen
VLA, combining feasible, proposal-aligned residual supervision,
pre-takeover critic target correction, and a learned residual bound
with entropy adjustment. On Cube Pick, Peg Insertion, and Lever Press,
the method achieved autonomous success rates of $65.7\%$, $80.0\%$,
and $70.0\%$, exceeding frozen-VLA EXPO-FT by $31.4$, $60.0$, and
$63.3$ percentage points at matched interaction budgets. The Lever
Press gain persisted when the final residual bound was matched.

A limitation of the present study is that the evaluation primarily assesses the assembled framework across three real-robot tasks and one simulation task. Future work will extend this evaluation across independent training runs, multiple operators, and more diverse task settings. Systematic component ablations and fixed-authority controls will further clarify the respective contributions of the actor channel, critic channel, and VRA. Another promising direction is outcome-based calibration of the supervision weights, which currently serve as relative preference signals derived from the critic.

\section*{Acknowledgments}
ChatGPT and Claude assisted in drafting, proofreading the entire manuscript, and prototyping code. The authors reviewed and edited them.

\bibliographystyle{IEEEtran}
\bibliography{reference}

\end{document}